\documentclass[conference]{IEEEtran}
\usepackage{times}
\usepackage[numbers]{natbib}
\usepackage{graphicx}
\usepackage{amsmath,amssymb}
\usepackage{url}
\usepackage{algorithm}
\usepackage{algpseudocode}
\usepackage{float}
\usepackage{multicol,capt-of}
\newtheorem{proposition}{Proposition}

\title{Online RL Must Earn Control of the Robot}
\newif\ifanonymous
\anonymousfalse
\ifanonymous
\author{Author Names Omitted for Anonymous Review. Paper-ID 2270}
\else
\author{\authorblockN{Shay Manor and Aniket Bera}
\authorblockA{Department of Computer Science\\
Purdue University\\
West Lafayette, IN 47907, USA\\
Email: \{manors, aniketbera\}@purdue.edu}}
\fi
\date{December 2026}

\begin{document}

\maketitle

\begin{abstract}
Reinforcement learning (RL) policies can outperform hand-designed controllers, but training them requires either a simulator, which takes substantial effort to build for each robot and task, or practice on the robot, where crashes damage hardware and learning is slow. Existing methods reduce these crashes by blending the policy with a classical controller and handing over control on a fixed schedule or by the learner's own uncertainty, neither of which reflects whether the robot is succeeding at its task. We hypothesize that a policy learns to outperform its controller fastest, and with the fewest hardware crashes, when it must earn control of the robot by completing the task. We introduce EARN, an online RL method that transfers control from the naive controller to the policy according to task outcomes. The policy's authority increases each time the robot completes the task and decreases each time it fails, and training keeps the policy similar to the controller while the authority is low. On a Boston Dynamics Spot, EARN doubles the speed of a tuned controller in 75 laps of practice, running at speeds where that controller crashes on every lap, and it is both faster and crashes less than prior online RL methods. On a simulated quadruped, quadrotor, and manipulator, EARN is the fastest of five methods at 1.7 to 2.6 times the controller's speed, and replacing its outcome-based rule with uncertainty-based rules yields a slower policy or more training crashes on every robot. With EARN, a robot can enter service with a simple controller and learn to surpass it on the job, so robots already deployed can improve online. Code is available at \url{https://github.com/ShayManor/EARN}.
\end{abstract}

\section{Introduction}

Robots in service often run a classical controller, which is simple to design and reliable at the speed it was tuned for. That speed is set before the robot enters service, and the robot repeats its task at that speed from then on. Making the robot faster means training a policy with reinforcement learning (RL), either in a simulator or online on the robot. Simulation has produced champion-level drone racing~\cite{kaufmann2023champion} and agile legged locomotion~\cite{hwangbo2019learning,lee2020learning,miki2022learning}, but the simulator must model contact, friction, actuator dynamics, and degradation accurately for each robot and task, and the mismatch that remains, the sim-to-real gap, lowers the policy's performance on hardware~\cite{zhao2020sim}. Online learning needs no simulator, but exploration is slow, and each crash risks damage and takes the robot out of service until it is reset~\cite{haarnoja2019learning,smith2022walk}.

\begin{figure}[!t]
    \centering
    \includegraphics[width=\columnwidth]{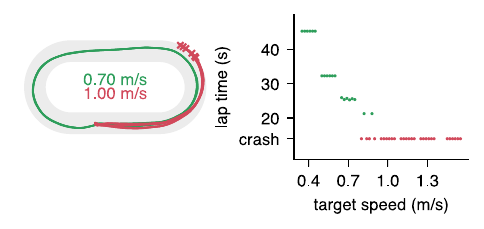}
    \caption{Pure pursuit on Spot: paths at two target speeds (left), and lap outcome against target speed (right).}
    \label{fig:limit}
\end{figure}

Raising the target speed of the existing controller avoids the simulator, but the controller fails at high speeds. Pure pursuit on a Boston Dynamics Spot completes all 6 laps of an oval track up to 0.70 m/s, some laps at 0.85 m/s, and no successful laps from 1.00 to 1.50 m/s (Fig.~\ref{fig:limit}). Its 6 laps at 1.00 m/s all leave the corridor on the outside of the first turn. Improving this limit requires a redesigned classical controller, or a policy that learns the robot's dynamics from data. A controller for higher speeds needs a model of the robot's slip and tilt in turns at those speeds, which is the modeling effort that the simulator requires.

Residual RL limits crashes in online learning by keeping the existing controller in the loop: the policy outputs a correction that is added to the controller's command~\cite{silver2018residual,johannink2019residual}, and the controller's command, tuned for the slow speed, remains part of every action after training. Other methods transfer control from the controller to the policy. The robot executes a weighted blend of the two commands, and the policy's authority rises toward 1, where the policy controls the robot alone~\cite{trumpp2026efficient,cramer2024cheq}. A schedule keeps raising the authority while the robot crashes (Section~\ref{sec:analysis}), and a rule based on the learner's uncertainty can hold it too low for the policy to gain speed (Section~\ref{sec:sensitivity}).

We hypothesize that a policy learns to outperform its controller fastest, and with the fewest hardware crashes, when it must earn control of the robot by completing the task. We present EARN (Earned Authority for Reinforcement learning from a Nominal controller), an online RL method that transfers control according to task outcomes. The authority starts at 0, rises one step after each lap the robot completes, and falls two steps after each lap it fails. The authority also weights the policy's training objective, which scales how far training moves the policy's command from the controller's (Proposition~\ref{prop:proximal}). Under EARN, a robot in service gets faster while it keeps doing its job.

The contributions of this paper are three-fold.

\begin{enumerate}
    \item EARN, an online RL method in which task outcomes set the policy's authority.
    \item A demonstration on a Boston Dynamics Spot, in which the policy doubles the controller's speed with fewer training crashes than the other RL methods.
    \item A simulation study of three robots and four baselines, in which EARN is fastest, with a sensitivity analysis of its design choices.
\end{enumerate}

\section{Related Work}
\label{sec:related}
\subsection{Policies Trained in Simulation}
Transfer from simulation to hardware depends on randomizing the simulator's dynamics~\cite{tobin2017domain,peng2018sim,tan2018sim}, on fitting them to data from the robot~\cite{chebotar2019closing}, or on a policy that identifies the dynamics online~\cite{kumar2021rma}. On Spot, a policy trained in simulation runs at 5.2 m/s after an evolutionary search fits the simulated actuator friction and torque limits to data recorded on the robot~\cite{miller2025high}, and simulation-trained policies have outflown optimal control on a racing drone~\cite{song2023reaching}. Each of these results required a simulator of the robot and its task, which EARN does not use.

\subsection{Learning on the Robot}
Quadrupeds have learned to walk on hardware from scratch in hours~\cite{haarnoja2019learning}, in one hour with a learned world model~\cite{wu2022daydreamer}, in 20 minutes~\cite{smith2022walk}, and in minutes with a dynamics model that includes the known rigid-body equations~\cite{levy2024learning}. A small car has learned to drive fast laps in a similar time from one slow demonstration lap~\cite{stachowicz2023fastrlap}. In these systems the policy has full authority from the first step, so falls and collisions occur throughout training. Surveys of RL on hardware list sample efficiency and safe exploration among its open problems~\cite{kober2013reinforcement,ibarz2021train,tang2025deep}.

Other systems add a safeguard around the learner. A learned recovery policy stands a quadruped up after each fall~\cite{smith2022legged} or takes over before a safety limit is violated~\cite{daneshmand2026slowrl}, and a robot arm supports a humanoid while it trains~\cite{hu2025robot}. Manipulation systems add human demonstrations and an operator who takes over when the policy errs~\cite{luo2025precise}, as in interactive imitation learning~\cite{kelly2019hg,hoque2021thriftydagger}. EARN's safeguard is the controller the robot already runs.

On race cars, a world model pretrained on simulated trajectories adapts to a full-size car in under one hour~\cite{remonda2026simulation}, and a policy pretrained on a set of tracks is fine-tuned on a new track in 15 minutes~\cite{siegert2026continual}. Both start from a pretrained policy or model. EARN's policy is randomly initialized.

\subsection{Residual Policies}
Residual RL adds a learned correction to the command of a fixed controller~\cite{silver2018residual,johannink2019residual}. For racing, the correction has been trained in simulation~\cite{trumpp2023residual,ghignone2025rlpp}, and DFLF trains it on the car~\cite{hildisch2025drive}. Residual policies also refine imitation policies for manipulation~\cite{ankile2025imitation,yuan2025policy,ankile2026residual}. The base command remains part of every action, so at speeds where the controller fails (Fig.~\ref{fig:limit}) the correction must cancel it. Under EARN the controller's share of the action falls to zero as the policy completes laps.

\subsection{Transferring Control on a Schedule}
$\alpha$-RPO executes a weighted blend of the controller's command and the policy's command and raises the policy's weight to 1 on a fixed schedule in simulation, and it leaves training on the robot to future work~\cite{trumpp2026efficient}. DAI anneals the same weight linearly in the number of training steps~\cite{cao2025dynamic}. Policy Decorator adds its residual with a probability that rises linearly~\cite{yuan2025policy}, and probabilistic policy reuse follows an earlier policy with a probability that decays within each episode~\cite{fernandez2006probabilistic}.

The same schedules appear in imitation. DAgger executes a mixture of an expert and the learner, with the expert's probability decaying over iterations, and trains the learner to reproduce the expert's actions~\cite{ross2011reduction}. An imitation or distillation term whose weight decays during training lets the learner exceed its teacher~\cite{rajeswaran2018learning,schmitt2018kickstarting,agarwal2022reincarnating}, and an exponentially decaying term of this kind has guided RL from a model-based driving controller~\cite{lu2026fading}. All of these schedules advance with training time whatever the robot's outcomes. Section~\ref{sec:analysis} tests a schedule of this kind in place of Eq.~\eqref{eq:gate}.

\subsection{Authority Set from the Learner's Estimates}
CORE-RL sets the weight of the blend from the temporal-difference error~\cite{cheng2019control}, BCF from the spread of a policy ensemble~\cite{rana2023bayesian}, and CHEQ from the spread of a critic ensemble~\cite{cramer2024cheq}. On a polishing arm, CHEQ's weight stayed near 0.2 after eight hours of training~\cite{cramer2025cheqing}. IBRL executes whichever of the imitation policy's action and the RL policy's action the critic values more~\cite{hu2024imitation}, and shadow-mode RL applies the same comparison to a conventional controller's action~\cite{gassert2024stepping}. Bolychev et al. execute the policy's action when its critic value exceeds the highest value seen in the episode, and otherwise with a probability that a schedule raises to 1~\cite{bolychev2026agency}.

APRL bounds the policy's actions in place of blending them. The bounds widen at every step and tighten when the prediction error of a learned dynamics model exceeds a threshold~\cite{smith2024grow}.

These rules rely on a critic, an ensemble, or a dynamics model that the learner estimates. EARN sets the weight from whether the robot completed each lap, and Section~\ref{sec:sensitivity} compares the two kinds of rule inside the same method.

\subsection{Authority Set from Task Performance}
Zhang et al. execute a weighted average of a supervisor's action and the learner's, lower the supervisor's weight by a fixed fraction each time the return reaches a target score, and scale the imitation term of the actor loss by the same weight~\cite{zhang2019towards}. The supervisor's weight never increases, and the method was tested in simulation. JSRL lets a guide policy act for the first steps of each episode and shortens that prefix when the evaluation return does not fall~\cite{uchendu2023jump}, but past the prefix the learner acts with full authority. TGRL adjusts the weight of a teacher's imitation reward by comparing the learner's return with the return of a second policy trained on the reward alone~\cite{shenfeld2023tgrl}. Affinita et al. alternate control between an expert and the learner in blocks of steps and learn the expert's share by policy gradient from the difference in advantage between the two kinds of block~\cite{affinita2026adaptive}.

Each of these rules compares the learner's return with a target score or with the return of another policy. EARN's rule uses lap completion alone and lowers the authority after a failure.

Curricula in simulation use task outcomes to set difficulty. A legged robot moves to harder terrain after it crosses its current terrain and to easier terrain after it covers less than half of the commanded distance~\cite{rudin2022learning}. The range of commanded velocities widens when the tracking reward exceeds a threshold~\cite{margolis2022rapid}. Automatic domain randomization widens or shrinks each randomization range when the success count crosses an upper or a lower threshold~\cite{akkaya2019solving}. In EARN a rule of this kind sets the policy's share of the action, on a task whose difficulty is fixed.

Equation~\eqref{eq:gate} has the form of a weighted up-down staircase, which psychophysics uses to find the stimulus level at which a subject responds correctly with a chosen probability~\cite{levitt1971transformed,kaernbach1991simple}. Proposition~\ref{prop:drift} is the equilibrium condition of that staircase for a step up of $\delta$ and a step down of $2\delta$.

\subsection{Demonstrations and Offline Data}
TD3+BC penalizes the distance between the learner's action and the action in its data with a term of fixed weight~\cite{fujimoto2021minimalist}, and relaxing that weight during online training improves the fine-tuned policy~\cite{beeson2022improving}. EARN lowers the weight as the authority rises. Demonstrations also enter RL through the replay buffer~\cite{vecerik2017leveraging,ball2023efficient}, through an auxiliary imitation loss~\cite{nair2018overcoming}, or through an offline stage that online RL then fine-tunes~\cite{nair2020awac,nakamoto2023cal,zhou2025efficient}. Policy expansion keeps the offline policy fixed and selects between it and a new policy by their critic values~\cite{zhang2023policy}, and LOKI imitates an expert for a random number of iterations before switching to policy gradient~\cite{cheng2018fast}. These methods learn from a fixed dataset collected before training. EARN has no such dataset, and the controller is evaluated at every state the robot visits.

\subsection{Safe Learning}
Safe RL constrains exploration with a specification, a model, or a learned estimate of risk~\cite{garcia2015comprehensive,brunke2022safe}. A shield overrides actions that violate a temporal-logic specification~\cite{alshiekh2018safe}, and the Simplex architecture switches to a verified controller at the boundary of its safe region~\cite{sha2001using}. Safety filters project the action onto a set computed from a dynamics model by reachability, barrier functions, or predictive control~\cite{wabersich2023data,cheng2019end}. Recovery RL learns a risk critic from offline data and switches to a recovery policy above a risk threshold~\cite{thananjeyan2021recovery}, constrained policy optimization bounds the expected cost of each policy update~\cite{achiam2017constrained}, and Bayesian optimization has tuned the gains of a quadrotor controller inside a safe set estimated by a Gaussian process~\cite{berkenkamp2016safe}. EARN uses no model, safe set, or risk critic and gives no safety guarantee, and the robot crashes during training (Fig.~\ref{fig:hardware}).

\subsection{Iterative Learning Control}
Iterative learning control (ILC) improves a controller over repetitions of one task by adding a correction computed from the tracking error of the previous repetition~\cite{bristow2006survey}. It has reduced path-tracking error on mobile robots~\cite{ostafew2013visual} and on a car driving highly dynamic trajectories~\cite{kapania2015path}. ILC tracks a fixed reference, so it lowers tracking error and leaves the speed of the reference unchanged, while EARN's policy sets its own speed. Learning model predictive control lowers lap time from one lap to the next~\cite{rosolia2018learning}, and learning-based MPC has raced a full-size car with a vehicle model corrected online from data~\cite{kabzan2019learning,hewing2020learning}. Both need a dynamics model and an optimization at every control step. EARN is model-free.
\section{Methods}
\subsection{Overview}
\begin{figure*}[t]
    \centering
    \includegraphics[width=\textwidth]{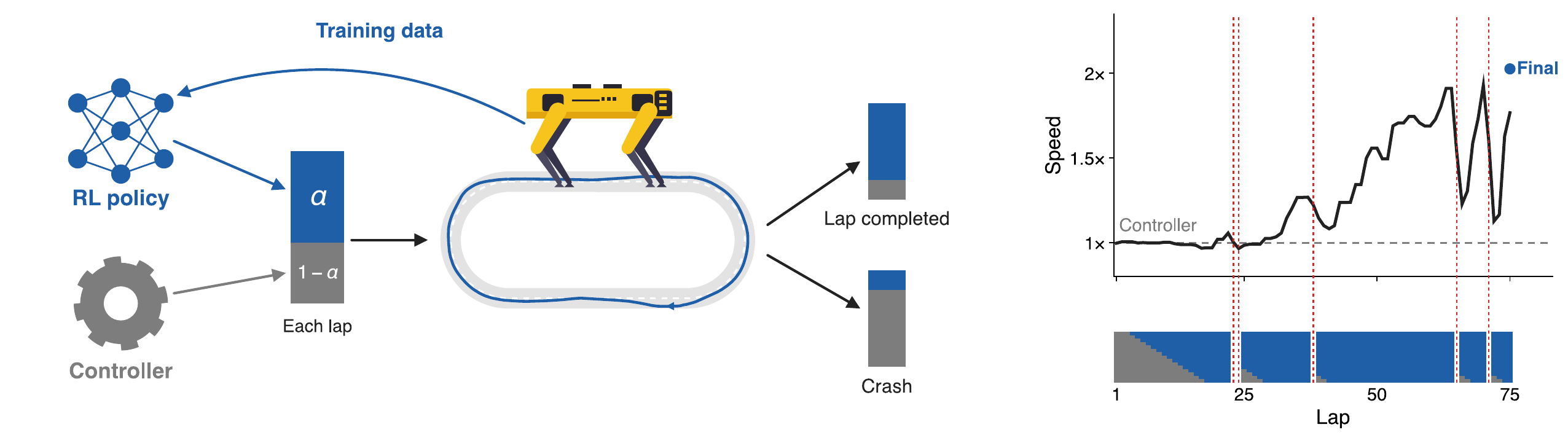}
    \caption{EARN trains a policy by blending the policy's action with a classical controller, where authority $\alpha$ increases based on completed laps.}
    \label{fig:method}
\end{figure*}

EARN trains a policy on the robot while the robot executes a blend of the policy's command and the existing controller's command, in which the weight on the policy's command, the authority $\alpha$, increases after each completed lap and decreases after each failed lap (Fig.~\ref{fig:method}).

We consider a robot that repeats one task under an existing controller, and we call each repetition a lap, as in one circuit of a track. The task is a Markov decision process (MDP) with state $s_t$, action $a_t \in [-1, 1]^m$, reward $r_t$, and discount factor $\gamma$. The controller maps the state to a command $u_c(s_t) \in [-1, 1]^m$. A crash is a violation of a task-specific safety limit, such as leaving the corridor around the reference path, and a lap fails if the robot crashes or exceeds a step limit.

\subsection{Components}
\subsubsection{Blended Action}
At control step $t$ of lap $k$ the executed action is
\begin{equation}
    a_t = (1 - \alpha_k)\, u_c(s_t) + \alpha_k\, \tilde{\pi}_t,
    \label{eq:blend}
\end{equation}
where $\alpha_k \in [0, 1]$ is the authority on lap $k$ and $\tilde{\pi}_t$ is the policy's command $\pi_\theta(s_t, \alpha_k)$, to which Gaussian exploration noise of standard deviation $\sigma$ is added on training laps with $\alpha_k > 0$. The distance of the executed action from the controller's command is $\alpha_k \| \tilde{\pi}_t - u_c(s_t) \|$, proportional to the authority. The authority $\alpha_k$ is an input to the policy network alongside the state, as in CHEQ~\cite{cramer2024cheq}, so the network outputs a separate command for each value of the authority.
\subsubsection{EARNed Control}
The authority is constant within a lap and is updated at each lap boundary from the outcome of that lap. With $\alpha_1 = 0$ and step $\delta = 1/K$,
\begin{equation}
    \alpha_{k+1} =
    \begin{cases}
        0 & k < W, \\
        \min(\alpha_k + \delta,\ 1) & k \ge W,\ \text{completed,} \\
        \max(\alpha_k - 2\delta,\ 0) & k \ge W,\ \text{failed,}
    \end{cases}
    \label{eq:gate}
\end{equation}
where completed and failed refer to lap $k$. The authority is zero for the first $W$ laps and needs $K$ completed laps to reach 1. Training continues after the authority reaches 1, and a failed lap lowers it to $1 - 2\delta$. The only input to Eq.~\eqref{eq:gate} is whether each lap was completed, so the authority is unaffected by the scale of the reward and by the critics' estimates.

\subsubsection{Critic}
The critics $Q_{\phi_1}$ and $Q_{\phi_2}$ are the twin critics of TD3~\cite{fujimoto2018addressing} with the authority as an additional input and one change to the target, in which the next action is the blend of Eq.~\eqref{eq:blend} at the authority $\alpha_k$ stored with the transition,
\begin{equation}
    a'_{t+1} = (1 - \alpha_k)\, u_c(s_{t+1}) + \alpha_k\, \pi_{\theta'}(s_{t+1}, \alpha_k),
    \label{eq:target}
\end{equation}
where $\theta'$ are the parameters of the target actor. A crash is the only terminal transition, and Appendix~\ref{app:impl} gives the critic loss and its target.
\subsubsection{Actor}
The actor network is trained by minimizing
\begin{equation}
\begin{aligned}
    \mathcal{L}(\theta) = \mathbb{E}_{(s, \alpha) \sim \mathcal{D}} \Big[ & -\alpha\, \frac{Q_{\phi_1}(s, \pi_\theta(s, \alpha), \alpha)}{c} \\
    & + \lambda (1 - \alpha)\, \big\| \pi_\theta(s, \alpha) - u_c(s) \big\|^2 \Big],
\end{aligned}
\label{eq:actor}
\end{equation}
where $\lambda$ is the weight of the imitation term, which follows TD3+BC~\cite{fujimoto2021minimalist}, and $c$, the larger of 1 and the batch mean of $|Q_{\phi_1}(s, u_c(s), \alpha)|$, normalizes the scale of the critic.
\begin{proposition}[Proximal step from the controller]
\label{prop:proximal}
For a state $s$ and an authority $\alpha \in (0, 1)$, minimizing the term inside the expectation of Eq.~\eqref{eq:actor} over the command is a proximal-point step on $Q_{\phi_1} / c$ from the controller's command $u_c(s)$ with step size $\eta_\alpha = \alpha / \big(2 \lambda (1 - \alpha)\big)$.
\end{proposition}
\begin{IEEEproof}
Fix a state $s$, an authority $\alpha \in (0, 1)$, and the constant $c$, and let
\begin{equation*}
    \ell(a) = -\alpha\, \frac{Q_{\phi_1}(s, a, \alpha)}{c} + \lambda (1 - \alpha) \big\| a - u_c(s) \big\|^2
\end{equation*}
be the term inside the expectation of Eq.~\eqref{eq:actor} as a function of the command $a$. Dividing by $-\alpha$ gives
\begin{equation*}
    -\frac{\ell(a)}{\alpha} = \frac{Q_{\phi_1}(s, a, \alpha)}{c} - \frac{1}{2 \eta_\alpha} \big\| a - u_c(s) \big\|^2,
\end{equation*}
with $\eta_\alpha = \alpha / \big(2 \lambda (1 - \alpha)\big)$. Since $\alpha > 0$, a command minimizes $\ell$ if and only if it maximizes the right-hand side, which is the objective of a proximal-point step on $Q_{\phi_1} / c$ from $u_c(s)$ with step size $\eta_\alpha$.
\end{IEEEproof}
The step size is 0 at $\alpha = 0$ and increases without bound as $\alpha$ approaches 1. Appendix~\ref{app:impl} gives the remaining details of the actor update.

\subsubsection{EARN}
At the start of lap $W + 1$ the actor is trained for 80 epochs to minimize $\| \pi_\theta(s, \tilde{\alpha}) - u_c(s) \|^2$ over the states recorded on laps $1$ to $W$, with $\tilde{\alpha}$ drawn uniformly from $[0, 1]$ for each sample.

\begin{proposition}[Drift of authority]
\label{prop:drift}
Let lap $k \ge W$ fail with probability $p_k$ given the history up to lap $k$. For $2\delta \le \alpha_k \le 1 - \delta$, Eq.~\eqref{eq:gate} gives an expected change $\mathbb{E}[\alpha_{k+1} - \alpha_k] = \delta (1 - 3 p_k)$ given that history, which is positive if and only if $p_k < 1/3$.
\end{proposition}
\begin{IEEEproof}
For $2\delta \le \alpha_k \le 1 - \delta$ the minimum and the maximum in Eq.~\eqref{eq:gate} are inactive, so $\alpha_{k+1} - \alpha_k$ equals $\delta$ with probability $1 - p_k$ and $-2\delta$ with probability $p_k$. The expected change is $(1 - p_k)\delta - 2 p_k \delta = \delta (1 - 3 p_k)$.
\end{IEEEproof}
The authority $\alpha = 1$ is reached only after the robot has completed at least one lap at each authority $j\delta$ for $j = 0, \dots, K - 1$.

\subsubsection{Algorithm}
Algorithm~\ref{alg:earn} lists the training loop, which runs for $N$ training laps (Table~\ref{tab:tasks}). The authority changes only between laps, an interval that Section~\ref{sec:analysis} compares with shorter ones. We use $K = 15$, $W = 3$, $\gamma = 0.995$, $\lambda = 2.5$, and $\sigma = 0.1$ on every robot, and Appendix~\ref{app:impl} lists the networks and the remaining settings.

\section{Experiments}
\subsection{Protocol}
\label{sec:protocol}
We test EARN on a Boston Dynamics Spot and on three simulated robots: Spot, a Crazyflie quadrotor, and a Franka arm. Each robot repeats a closed path under an existing controller (Table~\ref{tab:tasks}). Spot walks an oval with pure pursuit~\cite{coulter1992implementation} tuned to 0.70 m/s, the drone flies a three-dimensional figure-8, and the arm wipes a figure-8 on a table. Simulated Spot uses the hardware path, controller, and limits (Appendix~\ref{app:setup}).

A lap ends in a crash when the robot leaves the corridor around the path. Spot also crashes at a heading error above 82$^\circ$ or a trunk tilt above 16.5$^\circ$, the drone when it flips, and the arm when its contact force leaves 1.5 to 42 N. A lap also fails at a time limit of 57 s on Spot, 20 s on the drone, and 6 s on the arm. After a failed lap the robot is returned to the start of the path, and no method trains during the return. The reward is the speed of progress along the path minus tracking penalties and a fixed crash penalty (Appendix~\ref{app:rewards}).

We compare EARN with the controller alone and with four methods that learn on the robot from the same controller: iterative learning control (ILC)~\cite{ostafew2013visual}, DFLF~\cite{hildisch2025drive}, CHEQ~\cite{cramer2024cheq}, and IBRL~\cite{hu2024imitation}. Every method receives the same state and controller and trains only on the robot, with no pretraining in simulation. CHEQ and IBRL are trained on EARN's reward, and DFLF on the reward of its paper. The baselines use published hyperparameters, with network sizes and update rates matched to Spot's onboard computer (Appendix~\ref{app:baselines}).

\begin{algorithm}[!t]
\caption{EARN training loop.}
\label{alg:earn}
\begin{algorithmic}[1]
\Require controller $u_c$, step $\delta$, warmup laps $W$, training laps $N$
\State set $\alpha_1 = 0$
\State initialize $\pi_\theta$, $Q_{\phi_1}$, $Q_{\phi_2}$, and replay buffer $\mathcal{D}$
\For{lap $k = 1, \dots, N$}
    \If{$k = W + 1$}
        \State fit $\pi_\theta$ to $u_c$ on $\mathcal{D}$
    \EndIf
    \State copy $\pi_\theta$ into $\pi_{\mathrm{act}}$
    \Repeat
        \State execute $a_t$ from Eq.~\eqref{eq:blend} with $\pi_{\mathrm{act}}$ and $\alpha_k$
        \State store the transition in $\mathcal{D}$
        \State update $Q_{\phi_1}$, $Q_{\phi_2}$ with Eq.~\eqref{eq:target} and $\pi_\theta$ by Eq.~\eqref{eq:actor}
    \Until{lap $k$ is completed or fails}
    \State set $\alpha_{k+1}$ by Eq.~\eqref{eq:gate}
    \If{lap $k$ failed}
        \State return the robot to a start state
    \EndIf
\EndFor
\State \Return $\pi_{\mathrm{act}}$ and $\alpha_N$
\end{algorithmic}
\end{algorithm}

\begin{table}[!h]
    \caption{Tasks. The corridor is the largest allowed distance from the path.}
    \label{tab:tasks}
    \centering
    \begin{tabular}{llll}
        \hline
         & Spot & Drone & Arm \\
        \hline
        Path & 15.68 m oval & 3.95 m figure-8 & 1.04 m figure-8 \\
        Controller & Pure pursuit & PID & Force control \\
        Action & Velocity & Acceleration & Force \\
        Control rate & 20 Hz & 50 Hz & 50 Hz \\
        Corridor & 42 cm & 22 cm & 9.5 cm \\
        Training & 75 laps & 300 laps & 600 laps \\
        \hline
    \end{tabular}
\end{table}

On hardware, ILC trained for 20 laps. After training we freeze the weights and run three evaluation laps without exploration noise, with EARN at the authority of its last training lap. We report speed relative to the controller (the controller's lap time divided by the method's) and tracking error (the mean distance from the path) on these laps, and the number of training laps that crashed. In simulation a failed evaluation lap counts as twice the slowest completed evaluation lap on that task, and tracking error is averaged over completed laps. Hardware results are one run per method. Simulation results are means over 10 seeds unless stated.

\subsection{Spot Hardware}
EARN's evaluation laps are 2.03 times as fast as the controller's (1.25 against 0.61 m/s). DFLF reaches 1.67 times, CHEQ 1.17 times, and IBRL and ILC stay within 3\% of the controller. EARN crashed fewer than half as often as DFLF in training, the fewest of the RL methods.

EARN is less accurate than the controller. Its tracking error is 1.9 times the controller's, and only DFLF's is higher. CHEQ and ILC track better than the controller but gain at most 17\% in speed.

\begin{figure}[!t]
    \centering
    \includegraphics[width=\columnwidth]{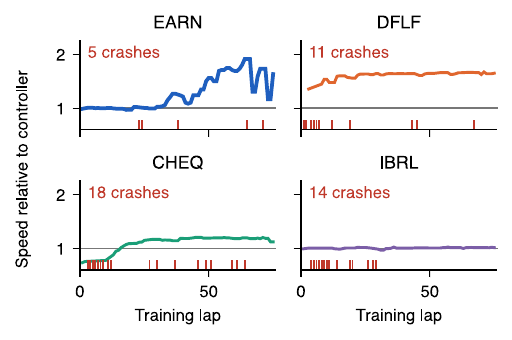}
    \caption{Speed relative to the controller on completed training laps on Spot, with a red mark at each lap that ended in a crash.}
    \label{fig:hardware}
\end{figure}

EARN gains its speed late in training (Fig.~\ref{fig:hardware}). It stays at the controller's speed while its authority rises from 0 on lap 3 to 1 on lap 18, and all of its crashes occur at an authority of 0.87 or higher. DFLF, CHEQ, and IBRL crash 7, 9, and 8 times in their first 13 laps, where EARN's authority is at most 0.6 and it does not crash. DFLF reaches its final speed by lap 20 and leads EARN until lap 52.

\subsection{Simulation}
\label{sec:simulation}
\begin{figure*}[t]
    \centering
    \includegraphics[width=\textwidth]{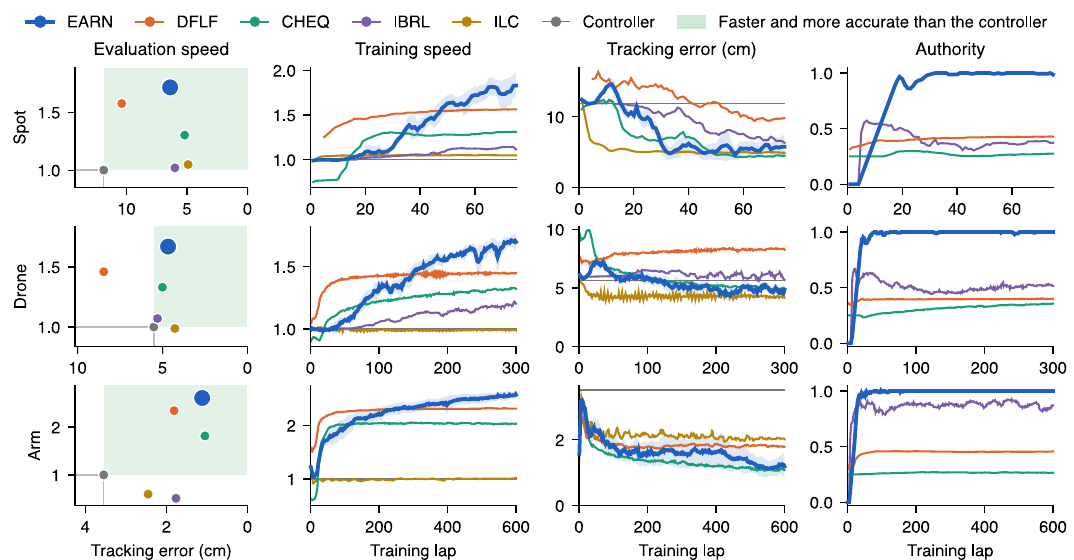}
    \caption{Simulation results for each robot: evaluation speed against tracking error, then speed, tracking error, and authority through training. Speeds are relative to the controller, authority is the policy's share of the executed action, and values are means over seeds with a 95\% interval for EARN's speed and tracking error.}
    \label{fig:simulation}
\end{figure*}

EARN is the fastest method on all three simulated robots, at 1.71, 1.67, and 2.61 times the controller's speed on Spot, the drone, and the arm (Fig.~\ref{fig:simulation}). The runner-up on every robot is DFLF, at 1.58, 1.46, and 2.34. ILC and IBRL finish below the controller's speed on the arm, where 47\% and 77\% of their evaluation laps fail.

EARN is also more accurate than the controller on every simulated robot, inside the shaded region of Fig.~\ref{fig:simulation}. Every method that tracks better is slower: CHEQ, ILC, and IBRL on Spot, ILC on the drone, and CHEQ on the arm. On the drone and the arm, the gap in tracking error between EARN and CHEQ is not significant.

EARN starts slower than DFLF and finishes faster (Fig.~\ref{fig:simulation}). DFLF passes the controller's speed in the first laps, while EARN's authority is low, then levels off. EARN's mean training speed passes DFLF's on every robot. Its tracking error peaks above the controller's during the hand-over on Spot and the drone, then falls as its speed rises and ends below half the controller's on Spot and the arm.

\subsection{Authority Analysis}
\label{sec:sensitivity}
We swap EARN's authority rule, Eq.~\eqref{eq:gate}, for two rules based on critic disagreement and change nothing else. The first is CHEQ's~\cite{cramer2024cheq}. At every control step after lap $W$ the standard deviation of a critic ensemble's estimates sets the authority through CHEQ's map, with its published thresholds. The second rule divides that standard deviation by the larger of 1 and the magnitude of the ensemble's mean estimate, which makes the thresholds independent of the reward scale. Each rule runs on 5 seeds for 75 laps on Spot, 300 laps on the drone, and 400 laps on the arm.

\begin{figure}[!t]
    \centering
    \includegraphics[width=\columnwidth]{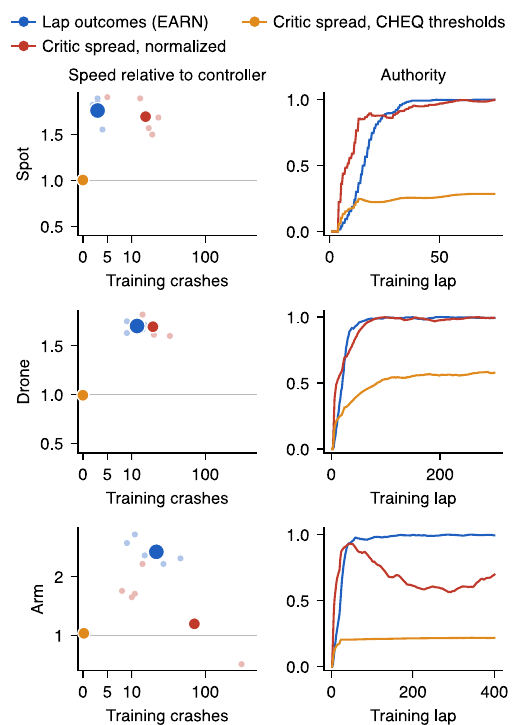}
    \caption{Evaluation speed against training crashes (left) and authority through training (right) under three rules that set the authority, as means over seeds with a small point for each seed.}
    \label{fig:rules}
\end{figure}

With CHEQ's thresholds the authority stays low (Fig.~\ref{fig:rules}). Its mean over the evaluation laps is 0.33 on Spot, 0.65 on the drone, and 0.22 on the arm. The robot crashes at most once per run and finishes within 4\% of the controller's speed. Under the normalized rule the authority reaches 1 on Spot and the drone, where the robot crashes 5.1 and 1.6 times as often as under EARN's rule. It finishes 4\% slower on Spot and within 1\% of EARN's rule on the drone. On the arm, one seed failed every evaluation lap, and the other four had fewer training crashes than EARN and lap times 9\% to 47\% longer than EARN's mean. Neither rule gives a higher mean speed than EARN's on any robot.

\section{Analysis}
\label{sec:analysis}
\begin{figure}[!t]
    \centering
    \includegraphics[width=\linewidth]{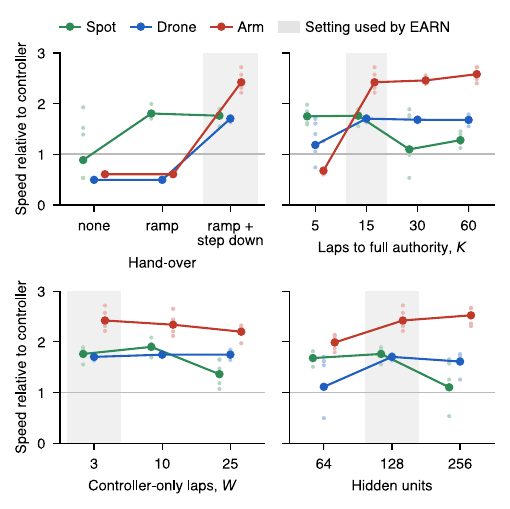}
    \caption{Evaluation speed with one setting of EARN changed at a time.}
    \label{fig:ablations}
\end{figure}

We change one setting of EARN at a time and run it on the seeds and budgets of Section~\ref{sec:sensitivity} (Fig.~\ref{fig:ablations}).

The step down in Eq.~\eqref{eq:gate} is necessary on the drone and the arm. Without it the authority rises by $\delta$ after every lap from lap $W$ and reaches 1 on lap 18, and both robots then fail all 15 evaluation laps. Spot finishes at 1.80 times the controller's speed on the same schedule, against 1.76 with the step down, and crashes 7.8 times in training, against 3.0.

With no hand-over the policy has full authority from lap $W + 1$, and Eq.~\eqref{eq:actor} is the actor loss of TD3 applied to an actor fitted to the controller. The drone then fails every training lap after lap $W$ and the arm crashes on at least 394 of 397, and neither completes an evaluation lap. Spot completes 9 of its 15 evaluation laps after a mean of 50.6 training crashes, against 3.0 for EARN.

A hand-over in $K = 5$ laps is worse on the same robots. The arm completes 3 of 15 evaluation laps and finishes below the controller's speed, and the drone completes 14 and finishes at 1.18 times it, against 1.70 with $K = 15$. Both runs agree with Proposition~\ref{prop:drift}: the arm fails $1/3$ of its laps, the rate of zero expected change, and its authority stays near 0.8, and the drone's failure rate falls to 0.14, below $1/3$, as its authority rises to 0.92. Spot is as fast with $K = 5$ as with $K = 15$.

Slower hand-overs of $K = 30$ and $K = 60$ finish within 7\% of $K = 15$ on the drone and the arm and are slower on Spot, whose 75 training laps leave at most 12 at full authority with $K = 60$.

Raising the authority within a lap gives no consistent gain over raising it once per lap. We raise it every 5 s, every 1 s, or every control step, by $\delta$ per lap of progress since the last raise, and a failed lap still lowers it by $2\delta$. The 5 s interval finishes at 1.84 times the controller's speed on Spot and the drone, against 1.78 and 1.70 for one raise per lap, and at 1.60 on the arm, against 2.42. The 1 s interval is slower than one raise per lap on every robot, and the control-step interval is within 0.13 of it on every robot. Spot uses 10 seeds in this comparison.

The best number of controller-only laps and the best network width differ by robot: $W = 25$ is slower on Spot and the arm and about as fast on the drone, hidden layers of 64 units are slower on every robot, and layers of 256 units are faster only on the arm.

\section{Discussion}

In these runs EARN's policy reached its final speed only at full authority, and only lap outcomes brought a working policy there on every robot. Under CHEQ's thresholds the authority never exceeds 0.7, and the policy stays near the controller's speed (Section~\ref{sec:sensitivity}). The normalized rule gives the policy more than half of the executed action on lap 4, the first lap after the controller-only laps, on every robot and seed. It finishes slower than EARN's rule on Spot and the arm and crashes more often on Spot and the drone, and on the arm its authority falls to 0.73 by the evaluation laps. A schedule with no step down also reaches 1, and the drone and the arm then fail every evaluation lap (Section~\ref{sec:analysis}). Equation~\eqref{eq:gate} raises the authority only after a lap completed at the current authority and lowers it after a failure, so the authority that reaches 1 belongs to a policy that completes laps.

A controller must already complete the task, because the robot depends on it for the first $W$ laps and for every lap at low authority. The task must repeat, because Eq.~\eqref{eq:gate} reads one outcome per lap. The robot must be able to fail a lap and start another, because a failed lap is the only event that lowers the authority.

EARN tracks the path less accurately than the controller on Spot hardware. It also crashes in training on Spot hardware (Fig.~\ref{fig:hardware}), since Eq.~\eqref{eq:gate} responds to a failed lap after it has happened. The authority is one number per lap, so a failure at one part of the path lowers the policy's share on all of it. The settings $K$, $W$, and the network width that we used are not the best for every robot (Section~\ref{sec:analysis}).

Each method ran once on hardware.

\section{Conclusion}
EARN trains a policy on the robot from an existing controller. The policy's share of each action rises after a completed lap and falls after a failed one. With this rule the policy outran the controller on Spot hardware and on a simulated quadruped, drone, and arm, and was faster than every baseline. Setting the authority from the critics' disagreement, as earlier methods do, gave a slower robot or more training crashes.

Many deployed robots run a classical controller on a task they repeat. With EARN, such a robot keeps working under that controller while a policy learns the task, and the policy takes over as it completes more laps. Robots already in service could get faster at the jobs they do every day.

\bibliographystyle{plainnat}

\bibliography{refs,refs_related}

\appendices
\section{Implementation Details}
\label{app:impl}
The actor and both critics are multilayer perceptrons with two hidden layers of 128 units and layer normalization~\cite{ba2016layer}, and the actor output passes through a hyperbolic tangent. All networks are trained with Adam, with learning rate $3 \times 10^{-5}$ for the actor and $3 \times 10^{-4}$ for the critics.

The policy's command in Eq.~\eqref{eq:blend} is clipped to $[-1, 1]$ after the exploration noise is added.

Each control step of a training lap adds the transition $(s_t, a_t, u_c(s_t), r_t, s_{t+1}, u_c(s_{t+1}), d_t, \alpha_k)$ to a replay buffer $\mathcal{D}$ of capacity 20{,}000, where $a_t$ is the executed action, $d_t = 1$ if the robot crashes at step $t$, and $d_t = 0$ otherwise. Minibatches hold 256 transitions, of which half are sampled uniformly from the buffer and half from its 500 most recent transitions.

Both critics are trained by minimizing the squared error to
\begin{equation}
    y_t = r_t + \gamma (1 - d_t) \min_{j \in \{1, 2\}} Q_{\phi'_j}(s_{t+1}, a'_{t+1}, \alpha_k),
\end{equation}
where $a'_{t+1}$ is the next action of Eq.~\eqref{eq:target} with the target actor's command replaced by $\operatorname{clip}(\pi_{\theta'}(s_{t+1}, \alpha_k) + \epsilon', -1, 1)$, and $\epsilon' \sim \mathcal{N}(0, 0.08^2 I)$ is clipped elementwise to $[-0.2, 0.2]$. The target parameters $\phi'_j$ and $\theta'$ are Polyak averages of $\phi_j$ and $\theta$ with rate $\tau = 0.01$. Since $d_t = 1$ only at a crash, the target contains the bootstrap term at lap completions and at step limits and omits it at a crash.

The normalizer $c$ in Eq.~\eqref{eq:actor} is held constant in the gradient. At $\alpha = 0$ Eq.~\eqref{eq:actor} is regression to the controller's command, and at $\alpha = 1$ it is the actor objective of TD3 scaled by $1/c$.

Gradient steps are taken only at control steps of training laps, once the buffer holds 100 transitions, with two gradient steps per control step on Spot and the drone and eight on the arm. The actor and the target actor are updated on every second gradient step. Gradient steps during a lap change $\pi_\theta$ and leave the copy $\pi_{\mathrm{act}}$ that the robot executes fixed until the next lap.

The $j$-th step before a crash in the same lap, for $1 \le j \le 19$, has $25 (20 - j) / 20$ subtracted from its stored reward.

\section{Robots}
\label{app:setup}
On Spot hardware the policy runs on the onboard computer and sends forward, lateral, and yaw velocity commands. The pose is Spot's visual odometry in a frame fixed by a fiducial tag at the start of the path, and the path is a spline through poses recorded while the robot was walked around the oval. After a failed lap Spot walks back to the start.

Simulated Spot is a velocity-level model in which the commanded velocities are tracked with first-order lags of 0.21 s (linear) and 0.17 s (yaw), lateral slip and understeer grow with speed, and the trunk tilts in turns and after jumps in the command. The drone is the Crazyflie 2.x model of safe-control-gym~\cite{yuan2022safe}, integrated at 1 kHz, with 18.5\% added mass, three times the drag, a 5 ms motor lag, a one-step command delay, constant wind, and velocity noise. The arm is a Franka Panda with joint inertia from MuJoCo~\cite{todorov2012mujoco}, a spring contact with the table, Coulomb and Stribeck friction, a 1 kg tool payload, and a one-step command delay, integrated at 200 Hz.

On every robot the state holds the tracking error, the robot's velocity, the curvature of the path ahead, the previous command, and the authority, together with the trunk tilt on Spot, the attitude on the drone, and the contact force and tool orientation on the arm. It has 14 entries on Spot, 24 on the drone, and 22 on the arm.

\section{Baselines}
\label{app:baselines}
Spot's onboard computer, an NVIDIA Jetson, must finish each update within the 50 ms control period. DFLF, CHEQ, and IBRL use hidden layers of 128 units, and CHEQ and IBRL take fewer updates per control step than in their papers. Their other hyperparameters are the published ones, and the simulated robots use the hardware settings.

CHEQ~\cite{cramer2024cheq} is soft actor-critic with an ensemble of 5 critics, of which 2 are sampled for each target, and each critic is trained on a random 80\% of the transitions. The standard deviation of the 5 estimates sets the weight on the policy's action through the paper's piecewise-linear map. The weight is 1 below a standard deviation of 0.03 and 0.2 above 0.15, and these thresholds are the published ones, with no rescaling to our rewards. The policy's action is uniformly random for the first 1{,}000 control steps, during which no updates are taken, the weight is drawn from $[0.2, 0.3]$ until step 5{,}000, and it is reset to 0.2 after each crash. The batch size is 256, the learning rate $3 \times 10^{-4}$, the discount 0.99, and the target rate 0.005. Each control step has 2 critic updates and 1 actor update. The paper's 20 critic updates need 300 to 500 ms on the Jetson.

DFLF~\cite{hildisch2025drive} is soft actor-critic whose output is added to the controller's command on the speed and heading axes, bounded to the paper's fractions of the actuator range, $-5\%$ to $20\%$ in speed and $\pm 36\%$ in heading. Its reward is the progress along the path at each step, with a penalty of 10 spread linearly over the 10 steps before a crash. It uses 3-step returns, a learning rate of 0.003, a discount of 0.96, 32 gradient steps per second, and a behavior policy copied from the learner once per second.

IBRL~\cite{hu2024imitation} uses TD3 with an imitation policy trained for 10{,}000 steps on the controller's first three laps, which replace the paper's human demonstrations. At each step the robot executes the imitation policy's action or the RL policy's action, drawn with probability proportional to $\exp(10\, Q)$, and both policies are trained with a dropout of 0.5. It uses 2 critics, 2 critic updates and 1 actor update per control step, a learning rate of $10^{-4}$, and a discount of 0.99. The paper's state-based configuration has 5 critics and 1024-unit layers.

ILC adds a correction to the last axis of the controller's command (the yaw rate on Spot and the lateral axis on the drone and the arm), stored in 64 bins along the path. After each lap the correction in every bin decreases by 0.35 times the mean lateral error and 0.18 times the mean heading error recorded two bins ahead on that lap, and it is clipped to $\pm 0.25$.

\section{Rewards}
\label{app:rewards}
In each reward $d_t$ is the crash indicator defined above and $e_t$ is the distance from the path in meters. On Spot the reward is
\begin{equation*}
    r_t = 1.8\, \dot{s}_t - 12\, e_t^2 - 0.8 (1 - \cos \psi_t) - 0.04\, \beta_t - 0.15\, \Delta_t^2 - 25\, d_t,
\end{equation*}
where $\dot{s}_t$ is the speed of progress along the path in m/s, $\psi_t$ is the heading error, $\beta_t$ is the trunk tilt in degrees, and $\Delta_t = \| a_t - a_{t-1} \|_\infty$. On the drone the reward is
\begin{equation*}
    r_t = \dot{s}_t - 2 (e_t / 0.22)^2 - 10\, d_t.
\end{equation*}
On the arm the reward is
\begin{equation*}
    r_t = 2.2\, f_t - 18\, e_t - 0.14\, | F_t - 15 | - 0.45\, \| \omega_t \| - 0.06\, \Delta_t - 30\, d_t,
\end{equation*}
where $f_t$ is the progress in laps per second, $F_t$ is the normal contact force in newtons, $\omega_t$ is the orientation error of the tool in radians, and $\Delta_t$ is the Euclidean norm of the change in the command sent to the arm's low-level controller.

\end{document}